\documentclass[pdflatex, sn-mathphys-num]{sn-jnl}

\usepackage{graphicx}%
\usepackage{multirow}%
\usepackage{amsmath,amssymb,amsfonts}%
\usepackage{amsthm}%
\usepackage{mathrsfs}%
\usepackage[title]{appendix}%
\usepackage{xcolor}%
\usepackage{textcomp}%
\usepackage{manyfoot}%
\usepackage{booktabs}%
\usepackage{algorithm}%
\usepackage{algorithmicx}%
\usepackage{algpseudocode}%
\usepackage{listings}%

\usepackage{float}
\usepackage{subcaption}
\usepackage{hyperref}

\theoremstyle{thmstyleone}%
\theoremstyle{thmstyletwo}%

\theoremstyle{thmstylethree}%

\begin{document}

\title[Article Title]{Experimental Study of Trajectory Planning for Positional Accuracy in Delta Parallel Robot}


\author[1,2]{\fnm{Arvin} \sur{Mohammadi}}\email{arvin.mohammadi@ut.ac.ir}

\author[1,2]{\fnm{Navid} \sur{Pasiar}}\email{navid.pasiar@ut.ac.ir}

\author[2,*]{\fnm{Mehdi} \sur{Tale Masouleh}\email{m.t.masouleh@ut.ac.ir}}

\author[1]{{\fnm{Mohammad Reza} \sur{Hairi Yazdi}}\email{myazdi@ut.ac.ir}}

\affil[1]{\orgdiv{Department of Mechanical Engineering}, \orgname{University of Tehran}}

\affil[2]{Human and Robot Interaction Lab, Department of Electrical and Computer Engineering, University of Tehran}

\affil[*]{Corresponding Author}


\abstract{
	This paper explores various trajectory generation techniques for a Delta Parallel Robot, including the Trapezoidal method, Cubic Spline, and polynomials of different degrees, evaluating these methods for real-world performance in high-speed pick-and-place operations using the Adept Cycle, a recognized standard for industrial tasks. Although the focus is on Delta robots, the findings may extend to other parallel robots used in industrial automation. Experimental challenges included initial robot setup, PID controller tuning, vision system calibration, and pick-and-place process configuration. Results show that the 11th-degree multi-point polynomial method achieved the lowest positional error during high-speed performance, with a mean absolute error of 0.2 millimeters, significantly outperforming other methods, some of which showed errors exceeding 4 millimeters. To assess performance over longer periods, experiments were extended from two seconds to six seconds. At six seconds, most error values dropped to about 0.02 millimeters, though some still exhibited higher errors, reaching up to 0.09 millimeters.}




\maketitle
 
\pagebreak

\begin{figure}[ht] 
	\centering
	\includegraphics[width=0.75\textwidth]{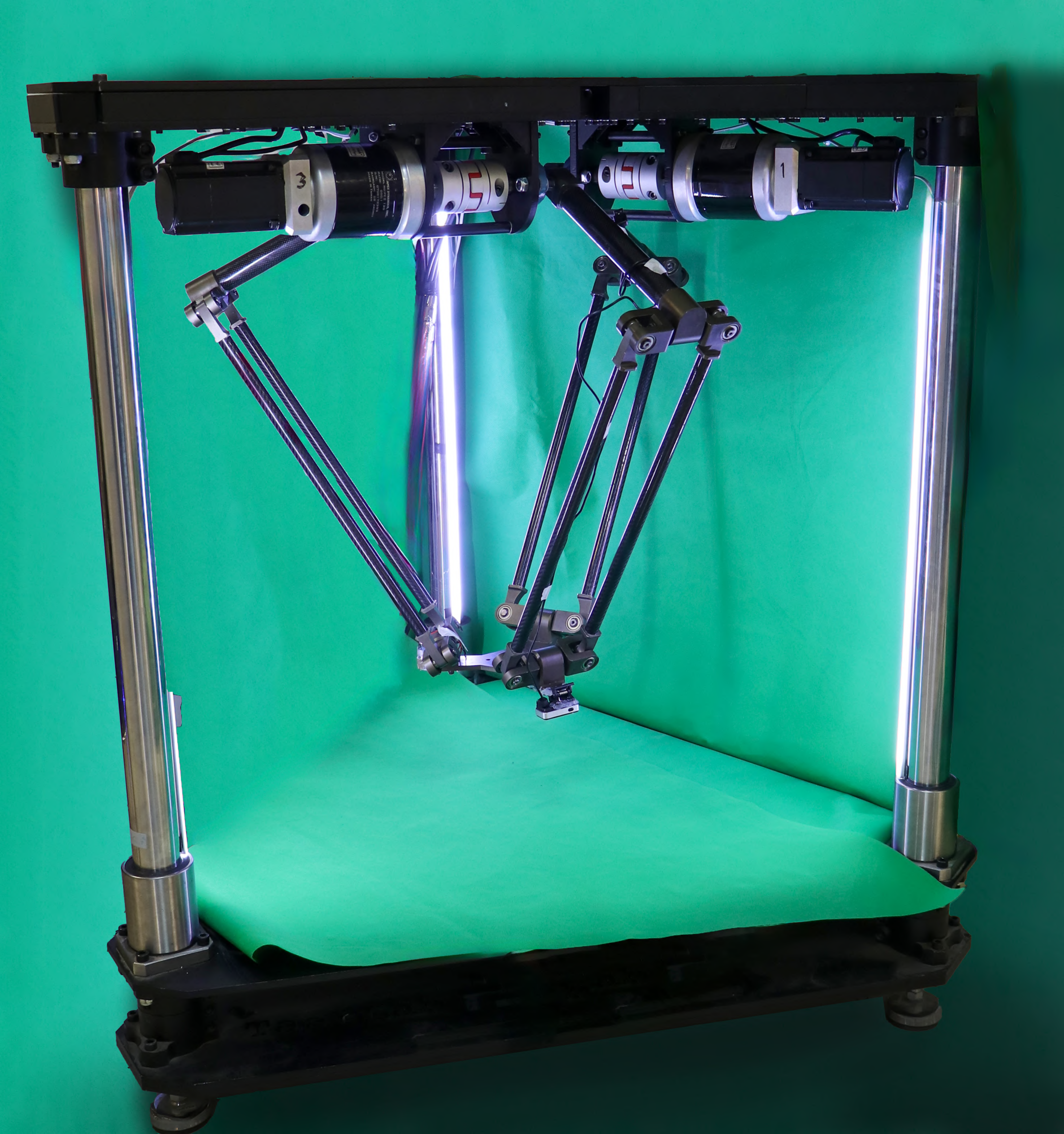}
	\caption{DPR developed by the Human-Robot Interaction Laboratory at the University of Tehran.}
	\label{fig:delta-robot}
\end{figure}

\section{Introduction}\label{section:introduction}

The increasing use of robots in industry has been driven by their ability to simplify repetitive or hazardous tasks~\cite{automation_to_collaboration, robotics_in_industry}. Industrial robots are typically categorized into two main types based on their mechanical structure: serial and parallel robots. Two primary examples of these classes are Unimate, a serial robot developed by George Devol in 1954, and the Gough-Stewart platform, a parallel robot built by Dr. Eric Gough around the same time period~\cite{history, manufacturing_in_finland}. Both types are widely employed across various industries, including assembly, manufacturing, parts handling, transport, and more~\cite{automation_to_collaboration, robotics_in_industry, parallel_application}. Serial robots have sequentially arranged links with individually controlled joints, while parallel robots feature multiple branches connected to a shared platform, with all branches coordinated to move the end effector. Under certain theoretical conditions, parallel robots can exhibit greater repeatability than serial robots~\cite{delta_repeatability,3_cru}. Consequently, a Delta Parallel Robot (DPR) was selected for the experiments in this study, as shown in Figure~\ref{fig:delta-robot}. There are numerous other differences between serial and parallel robots, aside from the ones discussed, that are beyond the scope of this study~\cite{delta_repeatability, delta_dynamics,3_cru}.  

The DPR was patented in the 1980s by Dr. Reymond Clavel at EPFL in Switzerland~\cite{delta_dynamics}. Its key innovation lies in its parallel mechanical structure, which offers significant advantages over serial robots in terms of speed, accuracy, and dynamic performance~\cite{delta_dynamics}. Unlike serial robots, such as the SCARA, where each joint must support the weight of subsequent links, the DPR---like other parallel robots---distributes most of the load between the fixed base and the end effector. This reduces inertia, enabling higher acceleration~\cite{delta_dynamics, delta_high_speed, delta_repeatability}. Originally designed for pick-and-place operations, DPRs have since found applications in various industries, such as packaging, assembly, and more~\cite{delta_high_speed}. This study focuses on pick-and-place tasks, a critical industrial process that involves the automated movement of objects, optimizing workflow efficiency and precision~\cite{ppo_review, robotics_in_industry}.

Pick-and-place operations rely on effective trajectory planning to maximize efficiency. This involves determining the optimal sequence of movements for a robot~\cite{trajectory_planning_survey, trajectory_planning_robotics}. Classical trajectory planning methods are essential, providing structured approaches that ensure smooth, efficient and sometimes proximate motion while meeting specific kinematic requirements~\cite{biagiotti, angeles, smooth_proximate_time_optimal}. In robotics, a range of trajectory planning techniques is employed for pick-and-place tasks, including linear, parabolic, trapezoidal, and Bezier curves, as well as higher-order methods like polynomials, Cubic Splines, and NURBS~\cite{biagiotti, angeles, trajectory_planning_trapezoidal, NURBs_jerkmin1, NURBs_jerkmin2}. For DPRs, specialized trajectories such as polar polynomials, semi-elliptic trajectories, Lame curves, quintic Pythagorean-Hodograph curves, and clothoids are used to optimize the Adept Cycle---the complete sequence of movements where the robot picks an object from a specified location and places it at a target destination. Effective trajectory planning ensures precision, reduces errors, and minimizes execution time~\cite{trajectory_planning__, trajectory_planning_bezier_curve, trajectory_planning_learning_algorithms, trajectory_planning_pso, trajectory_planning_pythagorean, analytical_trajectory_optimization, real_time_trajectory_planning}.  

The primary objective of this paper is to implement and compare various trajectory generation methods for a DPR using the Adept Cycle. The paper includes theoretical analyses of these algorithms, which are then applied to a DPR to evaluate their performance in controlled real-world conditions. Tests are conducted within the Adept Cycle framework to identify the most effective method for high-speed industrial pick-and-place applications. Key challenges addressed during the project involve configuring and setting up the DPR, including fixing the homing procedure, tuning PID controller parameters, calibrating the camera, and integrating an object detection algorithm to streamline the pick-and-place process. Additionally, these methods were tested beyond the Adept Cycle in applications such as automated food packaging, laboratory tube filling, and automatic bacterial culturing~\cite{navid,mona}.

The paper is organized as follows. Section~\ref{section:experimental-configuration-of-the-delta-parallel-robot} presents the robot's structural and hardware setup, along with a kinematic analysis. Next, the Pick-and-Place Procedure outlines how the experiments were conducted. Sections~\ref{section:applied-trajectory-planning-techniques-for-two-points} and~\ref{section:applied-trajectory-planning-techniques-for-multiple-points} introduce methods such as Parabolic, Trapezoidal, and S-Curve, along with Polynomial and Cubic Spline Interpolation for both point-to-point and multi-point trajectories. In Section~\ref{section:performance-evaluation-using-adept-cycle-tests}, each technique is assessed based on key performance metrics. Section~\ref{section:results-and-discussion} compares the effectiveness of the trajectory methods. Finally, the Conclusion summarizes the study's key contributions and insights.

\begin{figure*}[ht]
	\centering
	\includegraphics[width=0.8\textwidth]{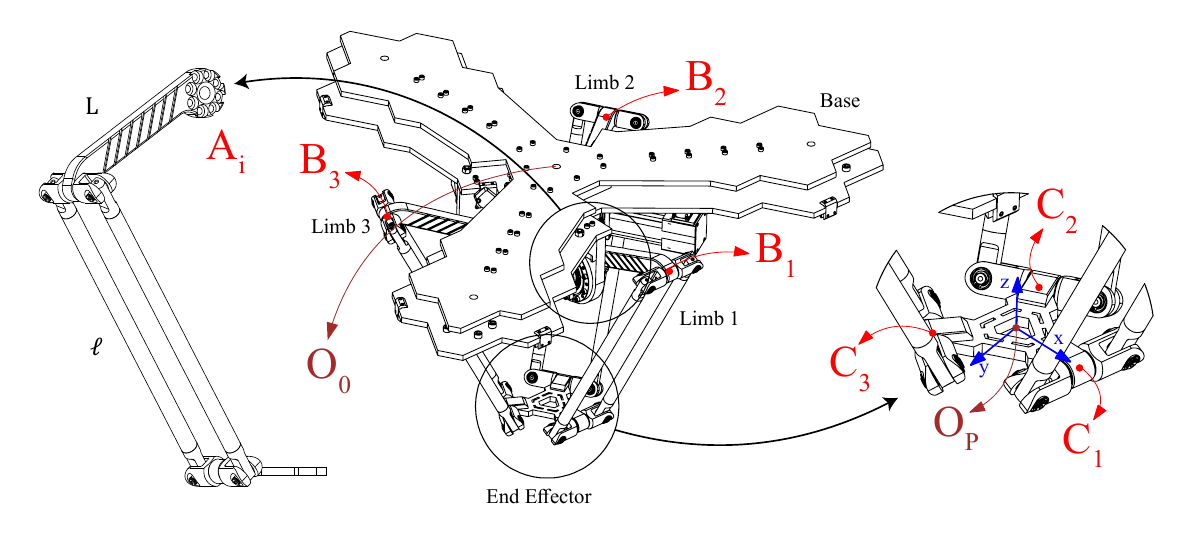}
	\caption{The kinematics of the DPR, as described in Section~\ref{subsection:kinematics}, are solved using the DPR schematic as a reference for the geometry.}
	\label{fig:delta-schematics}
\end{figure*}

\section{Experimental Configuration of the Delta Parallel Robot}\label{section:experimental-configuration-of-the-delta-parallel-robot}

The DPR used in the experiments was developed by the Human-Robot Interaction Laboratory at the University of Tehran~\cite{roudbari, yarmohammadi, ezzati, saadati, yourdkhani, yousefi, dastjerdi, jalili}, which is displayed in Figure~\ref{fig:delta-robot}. This section provides an overview of the robot's structure, followed by an analysis of its movement, including both Forward and Inverse Kinematic Problems (FKP and IKP). Finally, the operational steps for executing pick-and-place tasks are explained.

\subsection{Structure and Hardware}

\noindent
In constructing the DPR, the main body structure and fixed base platform are made of stainless steel, while the links are made of carbon fiber, and the end-effector is aluminum. This selection of materials ensures the fixed components have high strength and durability, while the moving parts remain both strong and lightweight. The robot is equipped with three \textit{Kinco SMH80S Servo Motor} motors, three harmonic gearboxes with a 1:50 ratio, and \textit{Kinco FD422} inverters, controlled via a \textit{Moxa Serial Connector}. The main components of the DPR are listed in Table~\ref{tab:robot-elements}. Since the robot uses non-absolute encoders, a homing procedure is required. This involves each arm moving slowly upward until it touches the enclosure ceiling, after which the motors stop and return to the nearest driver pulse~\cite{navid, mona}.

\begin{table}[t]
	\centering
	\small
	\caption{The main components of the DPR, shown in Figure~\ref{fig:delta-robot}, are listed.}
	\label{tab:robot-elements}
	\begin{tabular}{lc}
		\hline 
		\textbf{Component} & \textbf{Device} \\ \hline
		\text{Actuator} & {Kinco SMH805 Servo Motor} \\ 
		\text{Gearbox} & {1:50 Ratio Harmonics} \\
		\text{Inverter} & {Kinco FD422} \\
		\text{Serial Connection} & {Moxa Serial Connector} \\ 
		\text{Camera} & {Sony webcam} \\ 
		\text{Gripper} & {Replicated from 2F-85} \\ 
		\text{Gripper Controller} & {Arduino UNO} \\ \hline
	\end{tabular}
\end{table}

\subsection{Kinematic Analysis}\label{subsection:kinematics}

\noindent 
Robot kinematics involves calculating both FKP and IKP. FKP determines the end-effector's position and orientation from known joint parameters, while IKP calculates joint parameters from a given end-effector position~\cite{nouri, faraz, faraz_dpr}. The DPR schematic is shown in Figure~\ref{fig:delta-schematics}. The parameters $R$, $r$, $L$, and $l$ are defined as follows:

\begin{equation*} \small 
	\begin{cases}
		R \equiv \overline{O_0 A_i} \\ 
		r \equiv \overline{O_p C_i}
	\end{cases}
	, \quad 
	\begin{cases}
		L \equiv \overline{A_i B_i} \\ 
		l \equiv \overline{B_i C_i}
	\end{cases}
\end{equation*}

\noindent 
First, the position of $A_i$ relative to the base coordinate $O_0$ is then calculated, followed by the positions of $B_i$ and $C_i$. The position of $C_i$ is calculated relative to the end-effector, assuming the end-effector is at $\begin{bmatrix} X_P \ Y_P \ Z_P \end{bmatrix}$. Using the geometric constraint $l = \left| \overline{O_0 B_i} - \overline{O_0 C_i} \right|$, the following conclusion is drawn:

\begin{equation} \small 
	A_i \cos\theta_i + B_i \sin\theta_i + C_i = 0; \quad i = 1, 2, 3
\end{equation}

\noindent
and for the values of $A_i, B_i, C_i$, one has:

\begin{gather*} \small
	\begin{aligned}
		A_i & = 2LX_p\cos\gamma_i + 2LY_p\sin\gamma_i + 2(R-r)l \\ 
		B_i & = 2LZ_p \\ 
		C_i & = L^2 - l^2 + (R-r)^2 + 2(R - r)\cos(\gamma_i)X_p \\ 
		& + 2(R-r)\sin\gamma_iY_p + X_p^2 + Y_p^2 + Z_p^2
	\end{aligned}
\end{gather*}

\noindent
As a result, the IKP will be:

\begin{equation} \label{eq:kin-solution}\small 
	\theta_i = 2\arctan(\frac{-B_i \pm \sqrt{B_i^2-C_i+A_i}}{C_i - A_i}); i=1, 2, 3
\end{equation}

\noindent 
Based on Equation~(\ref{eq:kin-solution}), to solve FKP using the given values of $\theta_i$, the values of $X_P$, $Y_P$, and $Z_P$ can be determined numerically. For IKP, the equation can be solved for the values of $t_i = \tan \frac{\theta_i}{2}$.

\subsection{Pick-and-Place Procedure}

\noindent
This part outlines the developed workflow for pick-and-place operations. The process consists of three main stages, namely, task identification, trajectory generation, and task execution. An image of the workspace is taken using the camera mounted on the robot end-effector and through image processing, the target points are identified. The image detection method used is classical edge detection, as explained in ~\cite{mona,navid}. Extracting the real-world coordinates from the image coordinates is done through camera calibration using the pseudo-inverse method, as described in ~\cite{navid}. Based on the extracted path points, a trajectory is constructed and provided to the robot's PID controller as a reference. Finally, the movement sequence is defined and executed.

\begin{figure}[t]
	\centering
	\begin{subfigure}[b]{0.49\textwidth}
		\centering
		\includegraphics[width=\textwidth]{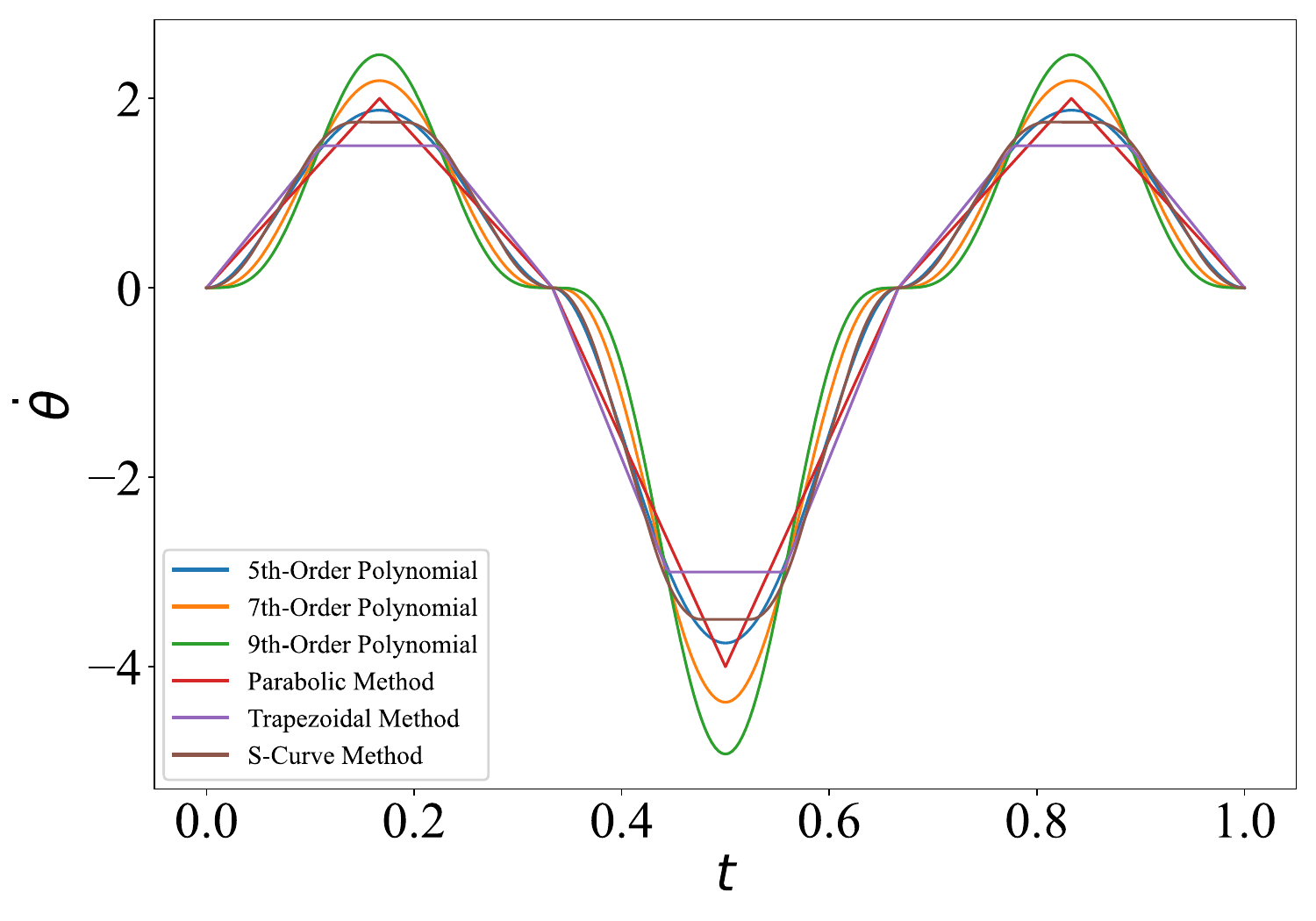}
		\caption{Interpolation through 4 points using point-to-point methods}
		\label{fig:interpolation-1}
	\end{subfigure}
	\hfill
	\begin{subfigure}[b]{0.49\textwidth}
		\centering
		\includegraphics[width=\textwidth]{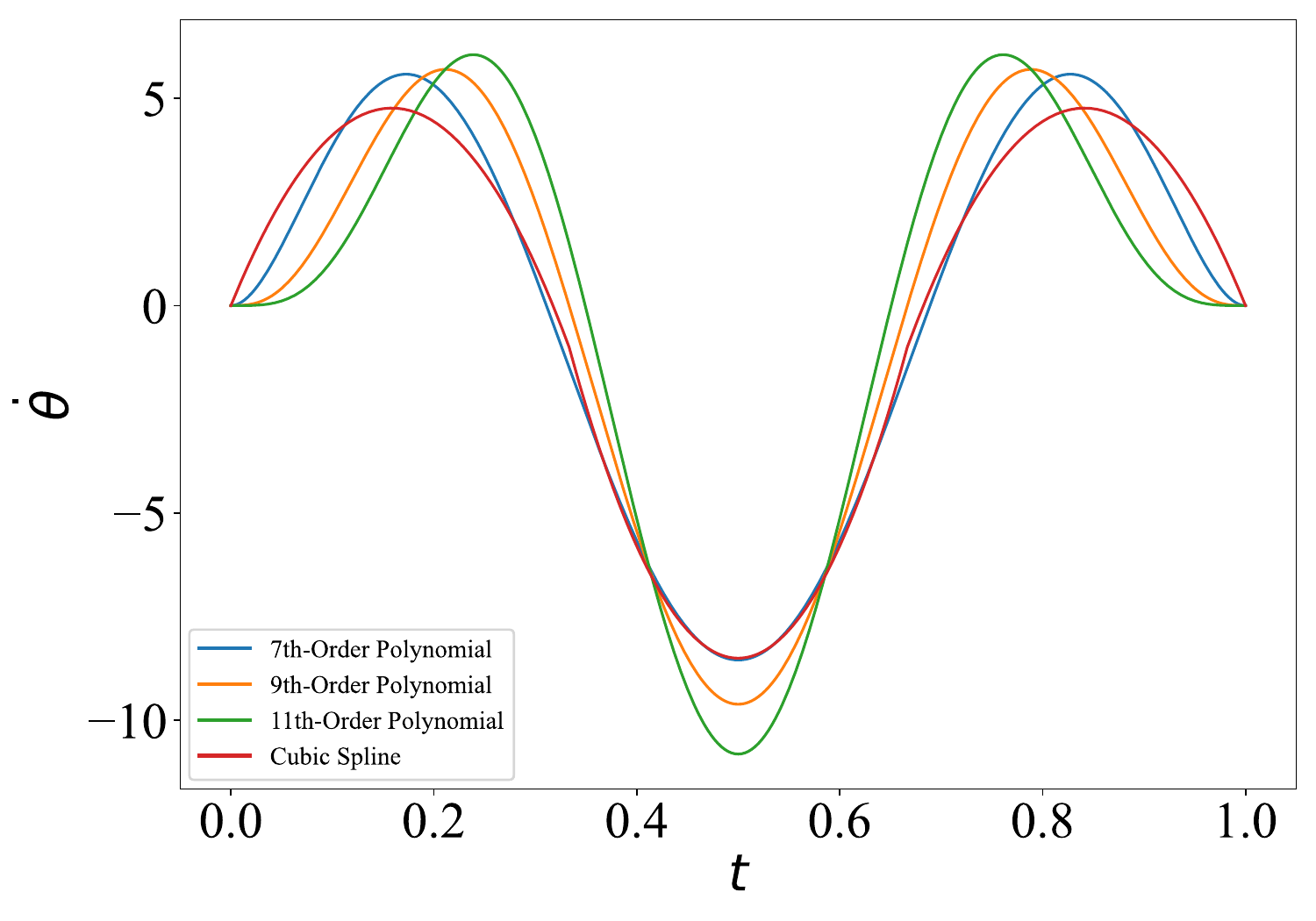}
		\caption{Interpolation through 4 points using multi-point methods}
		\label{fig:interpolation-2}
	\end{subfigure}
	\caption{Different interpolation methods result in variations in the robot's velocity profiles. Figures~\ref{fig:interpolation-1} and \ref{fig:interpolation-2} demonstrate how the robot's velocity behavior can differ significantly, even when following the same positional constraints.}
	\label{fig:interpolation}
\end{figure}

\section{Applied Trajectory Planning Techniques for Two Points}\label{section:applied-trajectory-planning-techniques-for-two-points}

\noindent
Two-point trajectory generation focuses on creating a smooth, efficient, and feasible trajectory between two points, similar to interpolating two values such as $\theta_I$ and $\theta_F$. While the simplest interpolation is linear, it is neither time-efficient nor practical. This paper examines the real-life performance of six point-to-point trajectory generation methods, which are illustrated in Figure~\ref{fig:interpolation-1}.

\subsection{Parabolic Trajectory Method}

\noindent 
There are mainly two phases in the Parabolic trajectory method: acceleration and deceleration~\cite{biagiotti}. This method is usually used in applications where mechanical wear is not a concern. Mathematically, it is expressed as:

\begin{equation} \label{eq:parabolic-base}
	\theta(t) = 
	\begin{cases}
		a_0 + a_1(t - t_0) + a_2(t - t_0)^2 & t_0 \leq t \leq t_1 \\ 
		a_3 + a_4(t - t_1) + a_5(t - t_1)^2 & t_1 \leq t \leq t_2 \\ 
	\end{cases}
\end{equation}

\noindent 
where $t$ is the time at each instance between the start and finish of the operation, $t_i$ are the time instances where the movement phase changes, and $a_i$ are constants that are calculated through kinematic constraints.

\subsection{Trapezoidal Trajectory Method}

\noindent
The Trapezoidal method is somewhat similar to the Parabolic method, with the main difference being that it consists of three phases, acceleration, constant velocity, and deceleration, rather than two~\cite{biagiotti}. This approach provides smoother velocity transitions. The function is defined as follows:

\begin{equation}
	\dot{\theta}(t) = 
	\begin{cases}
		a.t & \quad t_0 \leq t \leq t_1 \\ 
		v_{\text{max}} & \quad t_1 \leq t \leq t_2 \\ 
		-a.(t - t_3) + v_{\text{max}} & \quad t_2 \leq t \leq t_3 
	\end{cases}
\end{equation}

\noindent
where $a$ is the constant acceleration rate, and $v_{\text{max}}$ is the constant velocity.

\subsection{S-Curve Trajectory Method}

\noindent 
The S-Curve method generates a smooth, S-shaped velocity profile, where acceleration and deceleration transition along a gradual curve, reducing jerk, which is the rate at which acceleration changes~\cite{biagiotti}. The key distinction between this method and the previous one is the smoother motion profile, resulting from the continuous acceleration curve. In contrast to the Trapezoidal method, which has three phases, the S-Curve method involves seven: increasing acceleration, constant acceleration, decreasing acceleration, constant velocity, increasing deceleration, constant deceleration, and decreasing deceleration.

\subsection{Two-Point Interpolation Using Polynomials}

\noindent
Polynomial interpolation methods fit a polynomial equation to two points while considering kinematic constraints to produce a continuous trajectory. Higher-degree polynomials offer more flexibility and smoother trajectories~\cite{angeles}. Letting $s$ denote the polynomial, the interpolation is expressed as:

\begin{equation}
	\theta(t) = \theta_I + (\theta_F - \theta_I)s(t)
\end{equation}

\noindent
A 5th-degree polynomial takes the form $s(t) = a t^5 + b t^4 + c t^3 + d t^2 + e t + f$, with coefficients determined by kinematic constraints. For zero initial and final velocities, and zero initial and final accelerations, the coefficients are $a = 6, b = -15, c = 10, d = e = f = 0$. Similarly, 7th- and 9th-degree polynomials can be derived using additional constraints such as zero jerk and snap:

\begin{equation*}
	\begin{cases}
		s_5(t) & = 6.t^5 - 15.t^4 + 10.t^3 \\
		s_7(t) & = -20.t^7 + 70.t^6 - 84.t^5 + 35.t^4 \\
		s_9(t) & = 70.t^9 - 315.t^8 + 540.t^7 - 420.t^6 + 126.t^5 \\  
	\end{cases}
\end{equation*}

\noindent
These interpolations yield smooth velocity profiles, theoretically minimizing mechanical stress.

\pagebreak

\section{Applied Trajectory Planning Techniques for Multiple Points}\label{section:applied-trajectory-planning-techniques-for-multiple-points}

\noindent
Multi-point trajectory planning methods involve calculating a trajectory which passes through multiple points. The evaluation of these methods will be presented in the context of the Adept Cycle and supported by practical testing in the following sections. The interpolations are exemplified in Figure~\ref{fig:interpolation-2}.

\begin{figure}[t]
	\centering
	\begin{subfigure}[b]{0.49\textwidth}
		\centering
		\includegraphics[width=\textwidth]{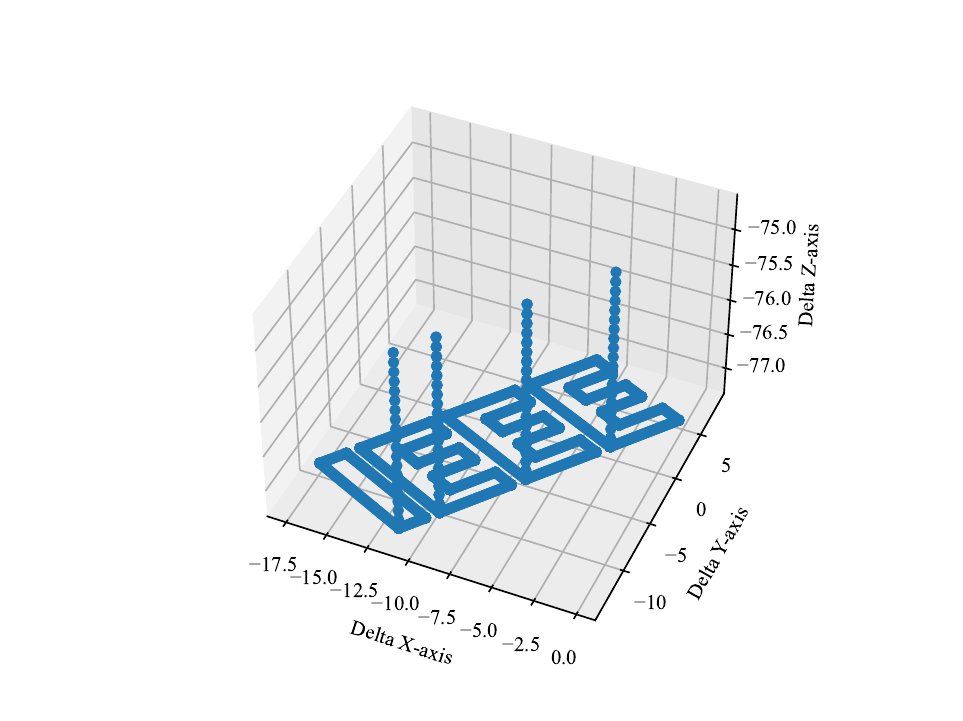}
		\caption{Desired pattern generated within the workspace margines}
		\label{fig:pattern-generation-1}
	\end{subfigure}
	\hfill
	\begin{subfigure}[b]{0.49\textwidth}
		\centering
		\includegraphics[width=\textwidth]{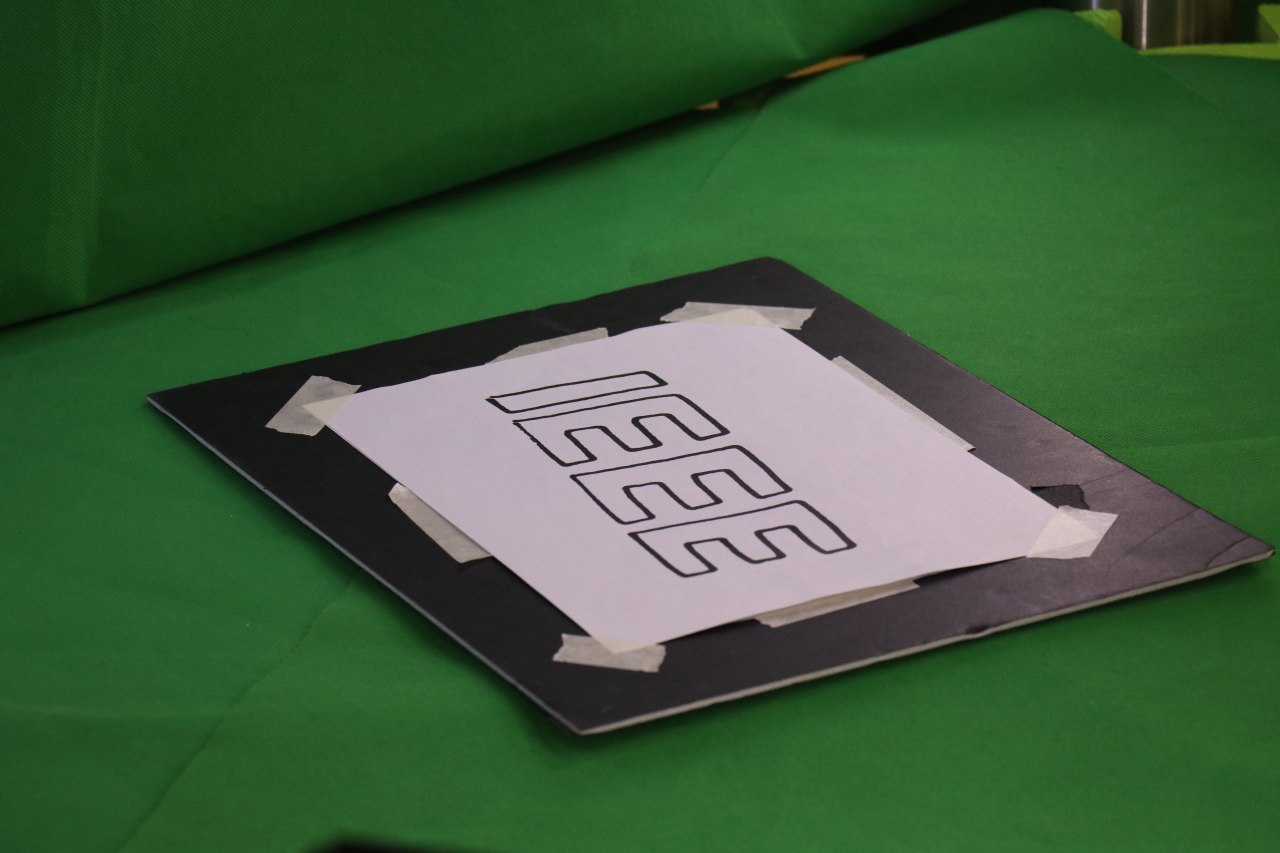}
		\caption{Practically implemented pattern}
		\label{fig:pattern-generation-2}
	\end{subfigure}
	\caption{Trajectory planning method of pattern generation employs a similar logic to CNC Machines' method of operation.}
	\label{fig:pattern-generation}
\end{figure}

\subsection{Multi-Point Interpolation Using Two-Point Methods}

\noindent
Trajectory planning methods from the previous section can be extended to scenarios with more than two points by generating sequential trajectories. For example, when planning a trajectory through points A, B, and C, the process begins by creating a path from A to B, followed by another from B to C. This step-by-step approach ensures smooth transitions between segments, forming a continuous overall trajectory. 

A key feature of this method is that the robot's velocity reaches zero at each key point. Initially, this was seen as a drawback, potentially causing instability in the robot's movement. However, practical implementation revealed its advantages in specific applications. For instance, in the microorganism culturing process described in~\cite{navid}, the robot should stop at each point to dispense precise volumes of liquid. While this method may not offer the smoothest trajectory, it proves essential in certain practical scenarios.

\subsection{Multi-Point Interpolation Using Higher-Order Polynomials}

\noindent
To extend two-point polynomial interpolation to multiple points, a higher-degree polynomial can be used to fit all the desired interpolation points. Instead of using a polynomial for just two points, a polynomial of degree $n-1 $ is applied for $n $ points. The coefficients are determined by solving a system of equations based on positional constraints. If kinematic constraints, such as initial and final velocity or acceleration, are also considered, the polynomial degree must be increased accordingly to ensure the number of constraints matches the number of coefficients.

\subsection{Cubic Spline Trajectory Method}

\noindent
This method employs polynomial interpolation differently by using cubic splines to divide the trajectory into segments, each defined by a cubic polynomial. These polynomials are fitted between trajectory points, ensuring continuity in position, velocity, and sometimes acceleration at segment boundaries. The polynomial coefficients are determined through boundary conditions and continuity constraints. Given key points $[\theta_0, \theta_1, \dots, \theta_n]$, the general form is written as follows:

\begin{equation} \small 
	\begin{aligned}
		\theta(t) & = \lbrace q_k(t), t \in [t_k, t_{k+1}], k=0, \dots , n-1 \rbrace \\ 
		\text{if} \quad q_k(t) & = a_{k0} + a_{k1}(t-t_k) + a_{k2}(t-t_k)^2 + a_{k3}(t-t_k)^3
	\end{aligned}
\end{equation}

\noindent 
As shown in ~\cite{biagiotti}, this method reduces computational cost compared to high-order polynomials and offers a generalizable solution~\cite{biagiotti}.

\begin{figure}[t]
	\centering
	\begin{subfigure}[b]{0.49\textwidth}
		\centering
		\includegraphics[width=\textwidth]{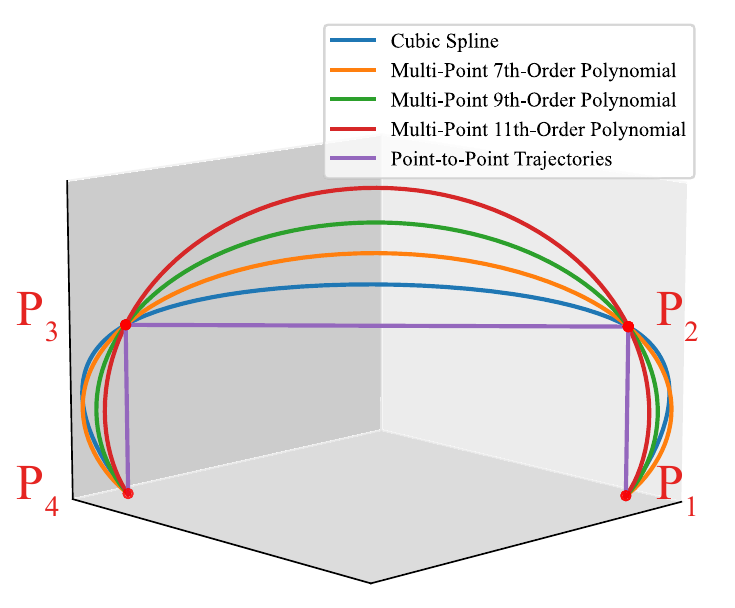}
		\caption{3D visualization of difference trajectory generation methods in theoretical form}
		\label{fig:3d-theoretical}
	\end{subfigure}
	\hfill
	\begin{subfigure}[b]{0.49\textwidth}
		\centering
		\includegraphics[width=\textwidth]{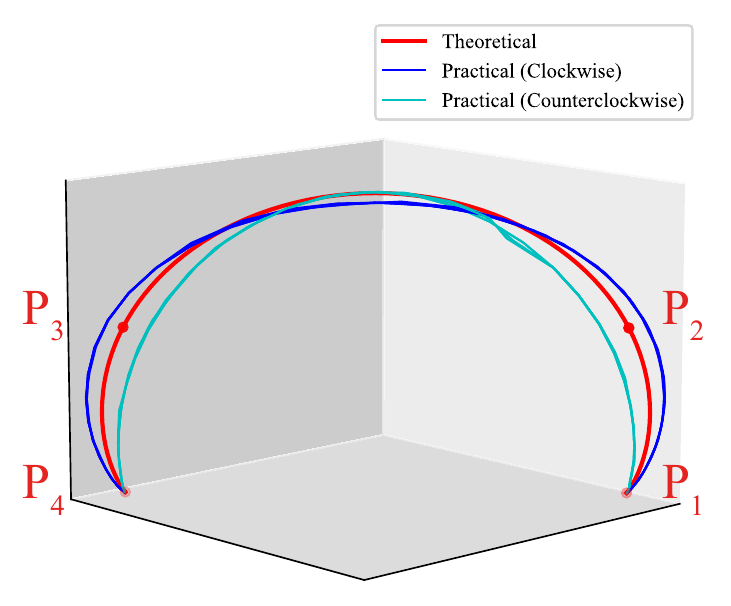}
		\caption{3D visualization showcasing the practical implementation of the multi-point 11th-order polynomial method.}
		\label{fig:3d-practical}
	\end{subfigure}
	\caption{The robot moves from \( P_1 \) through \( P_2 \) and \( P_3 \) before coming to rest at \( P_4 \). Since the reference trajectory provided to the robot is discrete, the controller inevitably introduces some error during operation. The objective is to determine which trajectory results in the least error at the final point of movement.}
	\label{fig:3d-trajectories}
\end{figure}

\subsection{Trajectory Pattern Generation}

\noindent
When a specific pattern is presented, traditional trajectory planning methods become ineffective. These methods typically rely on a limited number of waypoints to generate a complete trajectory, which does not align with the requirements of pattern generation. In this context, the trajectory is predetermined, eliminating the need for interpolation. Instead, it requires adjusting the density of sampled data points that form the reference array provided to the PID controller, similar to the logic used in G-code for CNC machines. A lower density of sampled points allows the PID controller to achieve higher speeds, particularly in straight-line movements through 3D space. Conversely, sharp corners necessitate a higher density of data sampling to maintain accuracy. One instance of using this approach is depicted in Figure~\ref{fig:pattern-generation}.

\begin{table*}[t]
	\centering
	\caption{This table presents the distance error data in centimeters from high-speed practical experiments. Each cycle lasts two seconds, totaling 20 seconds for five back-and-forth cycles. The error is defined as the difference between the generated trajectory and the actual motion.}
	\footnotesize
	\begin{tabular}{lcccc}
		\multicolumn{5}{c}{\textbf{Two-Point Methods}} \\ \hline
		\textbf{Method Name} & \textbf{Max Deviation} & \textbf{Mean Absolute Error} & \textbf{Error Variance} & \textbf{Final Error} \\
		\hline
		{Parabolic} & $3.8034$ & $1.2135$ & $0.8932$ & $0.4027$ \\ 
		{Trapezoidal} & $3.2938$ & $1.2209$ & $0.7845$ & $0.4411$ \\
		{S-Curve} & $3.6732$ & $1.2256$ & $1.0218$ & $0.3214$ \\ 
		{5th-Deg Poly} & $3.9337$ & $1.2244$ & $1.0467$ & $0.3418$ \\ 
		{7th-Deg Poly} & $4.3902$ & $1.2261$ & $1.3624$ & $0.2229$ \\ 
		{9th-Deg Poly} & $4.9103$ & $1.2288$ & $1.6235$ & $0.1632$ \\ 
		\hline \\
		\multicolumn{5}{c}{\textbf{Multi-Point Methods}} \\
		\hline
		\textbf{Method Name} & \textbf{Max Deviation} & \textbf{Mean Absolute Error} & \textbf{Error Variance} & \textbf{Final Error} \\
		\hline
		{Cubic Spline} & $2.6823$ & $1.3021$ & $0.4918$ & $0.3126$ \\ 
		{7th-Deg Poly} & $2.7564$ & $1.3268$ & $0.6453$ & $0.1145$ \\ 
		{9th-Deg Poly} & $2.9658$ & $1.3429$ & $0.8432$ & $0.0481$ \\ 
		{11th-Deg Poly} & $3.1701$ & $1.3957$ & $1.0952$ & $0.0253$ \\ 
		\hline
	\end{tabular}
	\label{tab:results-two-s}
\end{table*}

\begin{table*}[t] 
	\centering
	\caption{The data is presented in centimeters. Each cycle lasts three seconds, totaling 30 seconds for five back-and-forth cycles.}
	\footnotesize
	\begin{tabular}{lcccc}
		\multicolumn{5}{c}{\textbf{Two-Point Methods}} \\
		\hline
		\textbf{Method Name} & \textbf{Max Deviation} & \textbf{Mean Absolute Error} & \textbf{Error Variance} & \textbf{Final Error}\\
		\hline
		{Parabolic} & $0.5312$ & $0.1622$ & $0.0843$ & $0.0306$ \\  
		{Trapezoidal} & $0.4318$ & $0.1621$ & $0.0711$ & $0.0296$ \\  
		{S-Curve} & $0.4973$ & $0.1621$ & $0.0951$ & $0.0165$ \\  
		{5th-Deg Poly} & $0.5380$ & $0.1622$ & $0.0974$ & $0.0158$ \\  
		{7th-Deg Poly} & $0.6151$ & $0.1637$ & $0.1300$ & $0.0114$ \\  
		{9th-Deg Poly} & $0.6759$ & $0.1633$ & $0.1528$ & $0.0073$ \\  
		\hline \\
		\multicolumn{5}{c}{\textbf{Multi-Point Methods}} \\
		\hline
		\textbf{Method Name} & \textbf{Max Deviation} & \textbf{Mean Absolute Error} & \textbf{Error Variance} & \textbf{Final Error}\\
		\hline
		{Cubic Spline} & $0.3671$ & $0.1754$ & $0.0469$ & $0.0277$ \\ 
		{7th-Deg Poly} & $0.3697$ & $0.1765$ & $0.0569$ & $0.0079$ \\  
		{9th-Deg Poly} & $0.4005$ & $0.1809$ & $0.0753$ & $0.0036$ \\  
		{11th-Deg Poly} & $0.4342$ & $0.1866$ & $0.0987$ & $0.0034$ \\  
		\hline
	\end{tabular}
	\label{tab:results-three-s}
\end{table*}

\begin{table*}[t] 
	\centering
	\caption{The data is presented in centimeters. Each cycle lasts six seconds, totaling 60 seconds for five back-and-forth cycles.}
	\footnotesize
	\begin{tabular}{lcccc}
		\multicolumn{5}{c}{\textbf{Two-Point Methods}} \\
		\hline
		\textbf{Method Name} & \textbf{Max Deviation} & \textbf{Mean Absolute Error} & \textbf{Error Variance} & \textbf{Final Error}\\
		\hline
		{Parabolic} & $0.2244$ & $0.0791$ & $0.0208$ & $0.0079$ \\  
		{Trapezoidal} & $0.1904$ & $0.0794$ & $0.0176$ & $0.0055$ \\  
		{S-Curve} & $0.2176$ & $0.0785$ & $0.0236$ & $0.0029$ \\  
		{5th-Deg Poly} & $0.2297$ & $0.0788$ & $0.0244$ & $0.0041$ \\  
		{7th-Deg Poly} & $0.2743$ & $0.0787$ & $0.0282$ & $0.0013$ \\  
		{9th-Deg Poly} & $0.3001$ & $0.0795$ & $0.0349$ & $0.0015$ \\  
		\hline \\ 
		\multicolumn{5}{c}{\textbf{Multi-Point Methods}} \\
		\hline
		\textbf{Method Name} & \textbf{Max Deviation} & \textbf{Mean Absolute Error} & \textbf{Error Variance} & \textbf{Final Error}\\
		\hline
		{Cubic Spline} & $0.1748$ & $0.0862$ & $0.0135$ & $0.0067$ \\ 
		{7th-Deg Poly} & $0.1645$ & $0.0854$ & $0.0131$ & $0.0039$ \\  
		{9th-Deg Poly} & $0.1852$ & $0.0876$ & $0.0187$ & $0.0020$ \\  
		{11th-Deg Poly} & $0.1963$ & $0.0912$ & $0.0207$ & $0.0021$ \\  
		\hline
	\end{tabular}
	\label{tab:results-six-s}
\end{table*}

\section{Performance Evaluation Using Adept Cycle Tests}\label{section:performance-evaluation-using-adept-cycle-tests}

\noindent
In this section, the methods discussed earlier are implemented on the DPR using the Adept Cycle framework. Trajectory performance is evaluated based on positional error, a critical factor in high-speed pick-and-place operations. The primary metric is the final positional error at the end of each cycle, with additional metrics including error variance, mean absolute error, and maximum deviations from the reference trajectory. The Adept Cycle is defined by four key points in the DPR's 3D workspace:

\begin{equation*}
	\begin{aligned}
		P_1 = [-5, 5, -50], \quad P_2 = [-5, 5, -45]\\ 
		P_3 = [5, -5, -45], \quad P_4 = [5, -5, -50]
	\end{aligned}
\end{equation*}\\

\noindent 
The movement starts at $P_1$, passes through $P_2$ and $P_3$, and ends at $P_4$, then retraces the path in reverse. This cycle is repeated five times to ensure consistent results. Figure~\ref{fig:3d-theoretical} shows the 3D trajectory of the robot's end-effector for point-to-point and multi-point movements. The robot's controller deviates from the trajectory, as depicted in Figure~\ref{fig:3d-practical}, largely due to time constraints. In high-speed industrial settings, limited time restricts the controller's ability to precisely reach target points. This study focuses on identifying the trajectory that minimizes final positional error under these conditions.

The maximum deviation data shows how far the robot's actual motion deviates from the planned trajectory at any point. High deviations indicate struggles with staying on the intended path, which can be problematic for precision-dependent tasks. The mean absolute error reflects the average deviation across the entire trajectory, with lower values indicating better consistency and higher values pointing to persistent deviation. Error variance indicates the consistency of the robot's performance. High variance suggests erratic accuracy, while low variance indicates more predictable, stable errors. Finally, the final positional error directly measures the difference between the robot's actual stopping point and the target, which is crucial for assessing the success of high-speed pick-and-place tasks, where endpoint precision is vital.

The results for high-speed operations, shown in Table~\ref{tab:results-two-s}, indicate that the two-point methods, particularly the 9th-order polynomial, achieved an error of 1.6 mm. In contrast, multi-point methods, including the 9th and 11th-order polynomials, yielded lower errors of 0.4 mm and 0.2 mm, respectively. This demonstrates that multi-point methods provide better performance in high-speed tasks with time constraints. When the cycle time was extended to 3 seconds, accuracy improved significantly. The 9th-order polynomial for two-point methods reduced the error to 0.073 mm, while the 9th and 11th-order polynomials for multi-point methods further reduced the error to around 0.035 mm. These results, shown in Table~\ref{tab:results-three-s}, highlight the trade-off between speed and precision, with more time allowing for greater accuracy.

When the operation time is extended to 6 seconds per cycle, which is showcased in Table~\ref{tab:results-six-s}, the two-point methods, specifically the 7th and 9th-order polynomials, achieve accuracy with error values around 0.014 mm. The multi-point methods however, yield error values around 0.020 mm. This data suggests that while both methods perform well given additional time, the two-point methods begin to close the gap in terms of precision, even surpassing multi-point methods in some cases for steady-state error. 

\begin{figure}[t]
	\centering
	\begin{subfigure}[b]{0.49\textwidth}
		\centering
		\includegraphics[width=\textwidth]{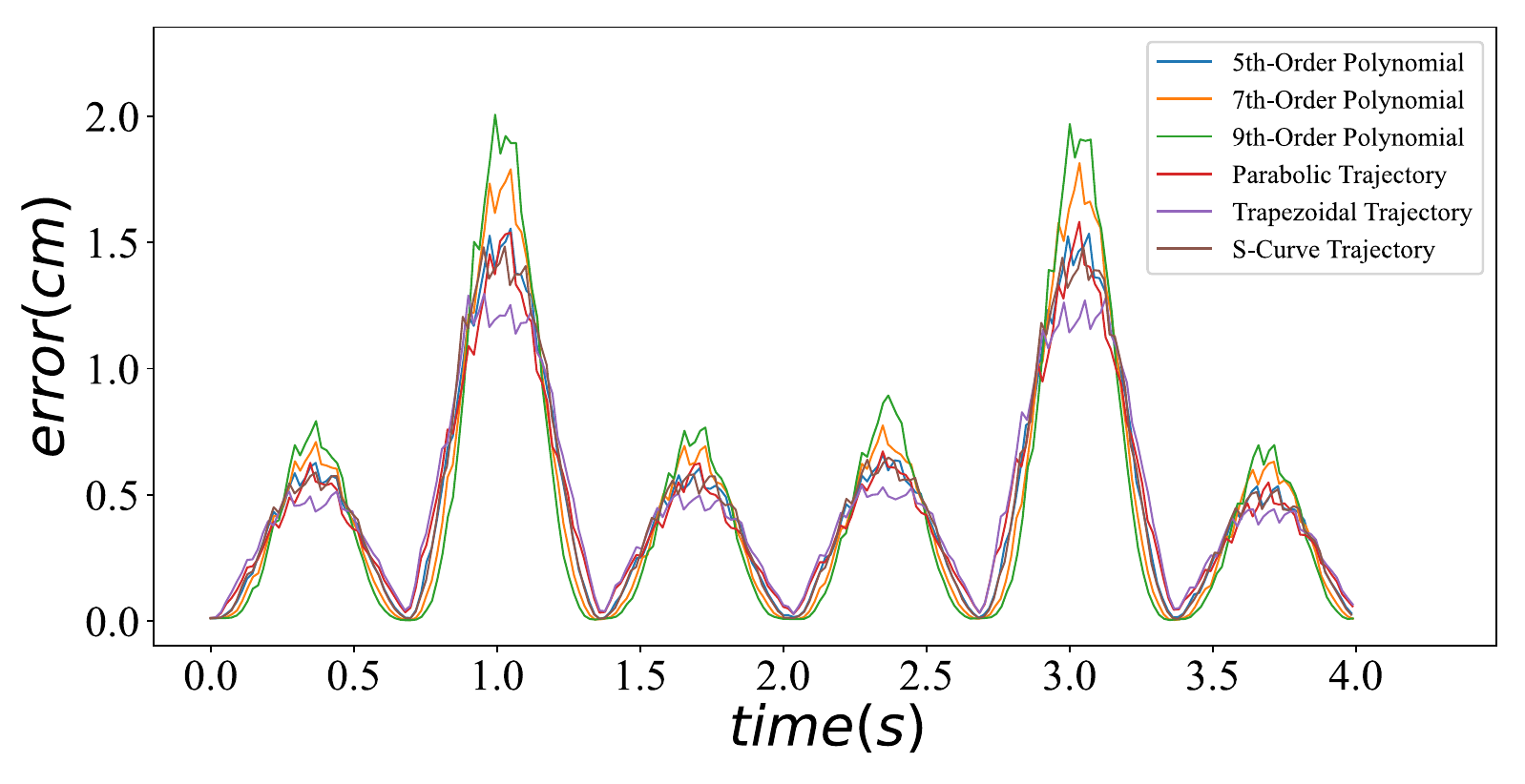}
		\caption{Mean Absolute Error for point-to-point methods}
		\label{fig:error-values-ptp}
	\end{subfigure}
	\hfill
	\begin{subfigure}[b]{0.49\textwidth}
		\centering
		\includegraphics[width=\textwidth]{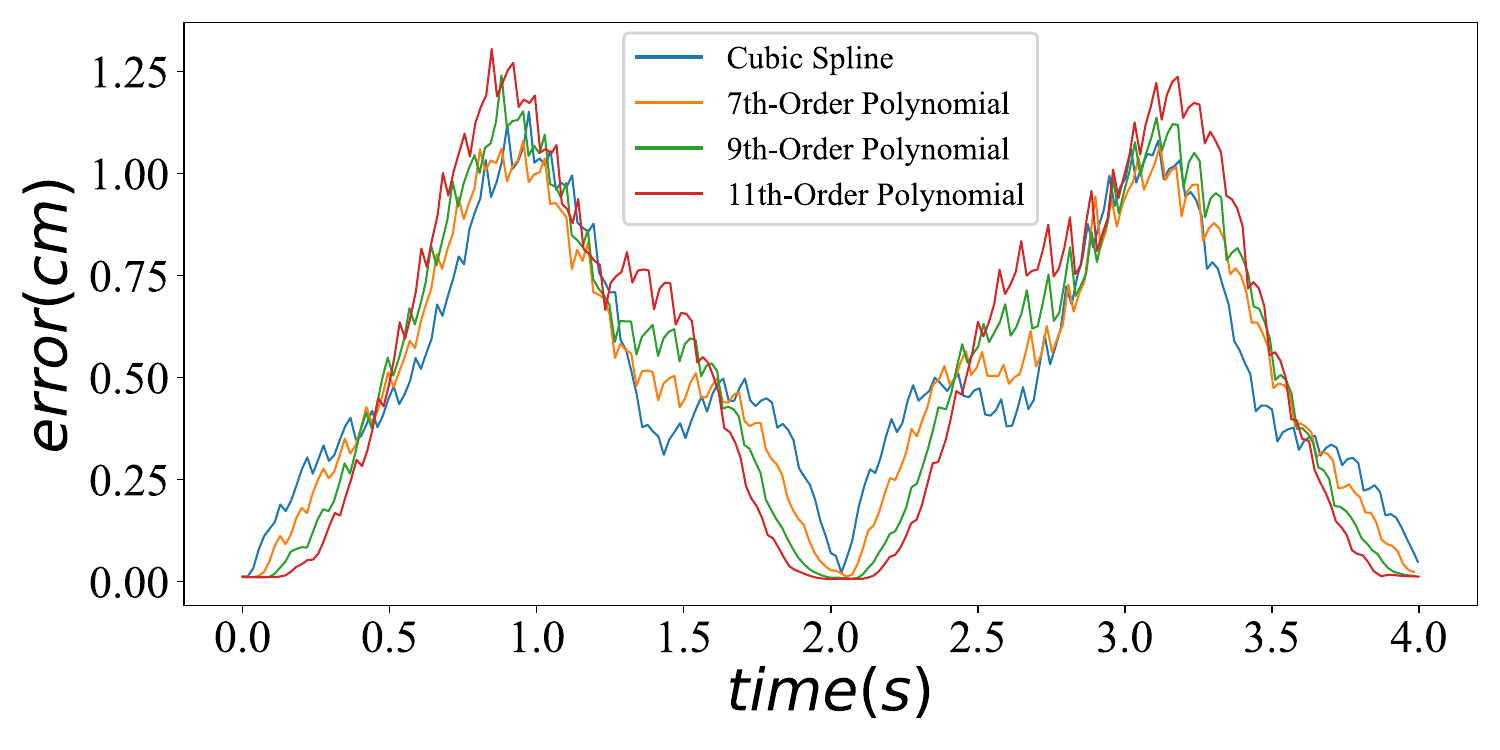}
		\caption{Mean Absolute Error for multi-point methods}
		\label{fig:error-values-mltp}
	\end{subfigure}
	\caption{Mean Absolute Error along the trajectory illustrates differences between the desired and the practical high-speed operation with a cycle time of 2 seconds.}
	\label{fig:error-values}
\end{figure}

In summary, for high-speed pick-and-place tasks, multi-point methods consistently perform better due to their ability to closely follow the desired trajectory under tight time constraints. However, when more time is available, two-point methods, particularly the 9th-order polynomial, tend to outperform in terms of final positional error. Ultimately, the decision between multi-point or two-point polynomials depends on the specific operational requirements. If precision at high speed is the priority, multi-point methods are preferable, but for slower operations with an emphasis on final accuracy, two-point methods may offer the best performance. The mean absolute error values for a cycle time of two seconds are displayed in the Figures~\ref{fig:error-values-ptp}~and~\ref{fig:error-values-mltp}.

\section{Results and Discussion}\label{section:results-and-discussion}

The primary objective of this paper is to determine which of the implemented methods offers the best performance in high-speed industrial pick-and-place operations. Data from practical testing includes error variance, mean absolute error, and maximum deviation from the desired trajectory, but the main performance metric is the final positional error. The results show that for high-speed tasks, multi-point methods, especially those using higher-order polynomials, consistently reduce final positional error. The 9th-order multi-point polynomial achieves an average final positional error of 0.4 mm, while the 11th-order method lowers it to 0.2 mm. In contrast, the best point-to-point method (9th-order polynomial) results in a higher error of 1.6 mm under the same conditions, indicating that multi-point methods are better suited for high-speed operations.

Interestingly, when the cycle time extends to 6 seconds, two-point methods such as the 7th and 9th-order polynomials achieve better accuracy to multi-point methods, with final positional errors around 0.014 mm. This suggests that for slower operations, simpler point-to-point methods can exceed the precision of multi-point methods. Notably, the methods with the lowest final positional error (9th and 11th-order multi-point) also show the highest error variance, indicating possible oscillations in the trajectory---an important consideration for real-world applications.

The trajectory planning methods discussed in this study are applied in real-life operations to verify the reliability of the findings. In ~\cite{mona} and ~\cite{navid}, three instances of using the aforementioned algorithms, such as 7th and 9th order polynomials and cubic splines, are presented. First, there is the swab sampling operation, typically used in biological laboratory settings. Second, the pipetting operation, which shares similarities with the previous task, is commonly used in genomic research and requires high precision and repeatability~\cite{navid}. Finally, there is the food-packaging operation, relevant to the food industry~\cite{mona}. Generally, the best results in these tasks are achieved when using higher-degree polynomials, which lead to a higher success rate in each operation. The degree of impact varies between 5\% and 10\%, depending on the speed at which the operation is performed. This further supports the findings of this study.

The process of choosing a trajectory also depends on the type of operation. For example, in ~\cite{navid}, an automated pipette filler uses a point-to-point 9th-order polynomial to move between predefined points and dispense liquid on a petri dish. Despite the higher accuracy of multi-point methods, the robot must stop at each key point, making point-to-point methods more suitable for that task. Similarly, the same paper describes a swab-based culturing method where pattern generation is prioritized, rendering neither point-to-point nor multi-point methods ideal, which highlights the need to select the appropriate trajectory based on the application.

\section{Conclusion}

In this study, several classic trajectory planning methods were implemented and evaluated for a DPR using the Adept Cycle framework. The results demonstrate that multi-point methods, particularly those using higher-degree polynomials, perform better in high-speed operations by minimizing final positional error. The 11th-degree multi-point polynomial method, for example, achieved a mean absolute positional error of 0.2 millimeters, significantly outperforming other methods, where some errors exceeded 4 millimeters. However, two-point methods, specifically the 9th-order polynomial, can achieve slightly better performance when more time is allocated for each operation cycle. Ultimately, the choice of trajectory planning method depends on the specific operational requirements. For high-speed tasks where time is limited, multi-point methods offer the best performance, with cycle times as short as two seconds. On the other hand, for slower operations where final positional accuracy is the priority, two-point methods with extended cycle times may be preferable. For future work, learning-based trajectory methods could be explored to assess whether they offer better performance, particularly in handling high-speed pick-and-place operations. Additionally, introducing obstacle avoidance in trajectory planning would provide a more realistic evaluation of how these methods perform in complex environments, where navigating around obstacles while maintaining precision is crucial in many industrial applications.

\section*{Acknowledgements}
This research was supported by the Human-Robot Interaction Laboratory at the University of Tehran. Additionally, AI assistance from ChatGPT-4o was used for grammar and spelling checks.

\section*{Statements and Declarations}

\subsection*{Competing Interest}
All authors certify that they have no affiliations with or involvement in any organization or entity with any financial interest or non-financial interest in the subject matter or materials discussed in this manuscript.

\subsection*{Author Contribution}
A.M. conducted the research, performed the experiments, and wrote the manuscript. N.P. prepared the figures and assisted in the experimental process. M.T.M. supervised the research, provided critical feedback, and contributed to refining the manuscript. M.R.H.Y. provided advisory support throughout the study. All authors reviewed and approved the final manuscript.

\subsection*{Funding}
Authors declare that no funding was received to assist with the preparation of this manuscript.

\subsection*{Ethical Approval and Consent to Participate}
Not applicable.


\subsection*{Data Availability}
The data supporting the findings of this study are available at \href{https://github.com/Arvin-Mohammadi/Delta-Robot-Trajectory-Planning-V3/tree/main/Code}{this GitHub repository}. The data includes the robot's velocity and position history, along with other technical details elaborated within the repository. Additionally, a video demonstration of the bachelor thesis results can be viewed on \href{https://www.linkedin.com/posts/mehdi-tale-masouleh-874a477_bachelor-thesis-of-arvin-mohammadi-in-collaboration-activity-7399058503895646208-aJXU?utm_source=share&utm_medium=member_desktop&rcm=ACoAAFwcJuQBG6hyJw1GBCpzePSdCmUENNxfcyA}{LinkedIn}.

\subsection*{Code Availability}
The code used in this study is available at \href{https://github.com/Arvin-Mohammadi/Delta-Robot-Trajectory-Planning-V3}{this GitHub repository}.

\bibliography{sn-bibliography}

\end{document}